\documentclass[letterpaper]{article}
\usepackage[preprint]{aaai2027}
\usepackage[hyphens]{url}
\usepackage{graphicx}
\usepackage{natbib}
\usepackage{caption}
\usepackage{algorithm}
\usepackage{algorithmic}
\usepackage{booktabs}
\usepackage{amsmath}
\usepackage{amssymb}
\usepackage{mathtools}
\usepackage{amsthm}
\usepackage[capitalize,noabbrev]{cleveref}
\graphicspath{{figures/}}

\theoremstyle{plain}
\newtheorem{theorem}{Theorem}[section]

\theoremstyle{definition}

\theoremstyle{remark}
\newtheorem{remark}[theorem]{Remark}
\crefname{assumption}{Assumption}{Assumptions}
\Crefname{assumption}{Assumption}{Assumptions}

\newcommand{\R}{\mathbb{R}}
\newcommand{\1}{\mathbf{1}}
\newcommand{\E}{\mathbb{E}}
\newcommand{\Prob}{\mathbb{P}}
\newcommand{\calD}{\mathcal{D}}
\newcommand{\calX}{\mathcal{X}}
\newcommand{\calZ}{\mathcal{Z}}

\title{A General Framework for Post-Hoc Predictive Distributions\\on Fixed Regression Models via Local Error Distributions}
\author{Breno Freitas\textsuperscript{1}, Youcef Msaid\textsuperscript{1}, Tiago A. Almeida\textsuperscript{2}}
\affiliations{
\textsuperscript{1}Shopify\\
\textsuperscript{2}Universidade Federal de S\~{a}o Carlos (UFSCar)\\
\{breno.freitas, youcef.msaid\}@shopify.com\\
talmeida@ufscar.br
}

\begin{document}
\maketitle

\begin{abstract}
Accurate regression uncertainty quantification requires predictive distributions,
but deployed point models are often unavailable for retraining, and interval-only
procedures do not return one. We introduce Non-parametric Local Error
Distributions (NLED), a localizer-agnostic post-hoc framework that augments any
fixed continuous predictor $M$ with a sample-based predictive distribution. Given
a calibration set, NLED estimates a local empirical CDF of signed residuals
around each query in a representation $Z=\phi(X)$ and shifts it by $M(x)$, using
nearest-neighbor, kernel, forest, or matching localizers within a single
construction; fixed-taxonomy residual calibration arises as the coarse-localizer
special case. One fit yields a full predictive CDF and locally adaptive,
potentially asymmetric intervals at every level, without likelihood assumptions
or retraining $M$. Under stated regularity conditions we bound query-specific CDF
error by representation loss, locality bias, and finite-neighbor sampling, and
show that the $k$-NN specialization attains the known minimax CRPS rate in
representation space. An optional conformal predictive-system layer adds
finite-sample marginal validity. Across 26 datasets and five outer folds, NLED
matches per-fold-tuned fixed-taxonomy calibration in CRPS without predefining a
taxonomy, and returns finite intervals at every reported level where the
taxonomy-based comparator does not; unconstrained retrained distributional models
remain preferable when the point model may be replaced.
 \end{abstract}

\section{Introduction}
\label{sec:intro}

Downstream regression decisions often require a predictive distribution, not only
a point. Distributional regression, deep ensembles, and Bayesian approximations
can provide one, but generally require retraining under a likelihood or model
class \citep{Lakshminarayanan2017,Gal2016,Schlosser2019}. Conformal prediction
wraps a fixed model and gives finite-sample marginal coverage, but most methods
return one set at a chosen level rather than a complete predictive law
\citep{Vovk2005,Angelopoulos2022}. Conformal predictive systems (CPSs) bridge this
gap with calibrated predictive CDFs \citep{Vovk2019}.

We study the constrained setting in which a point model is already deployed and
may be neither retrained nor replaced. The question is consequently not how to
train a new distributional model, but what predictive distribution can be added
to a frozen predictor. Let $M:\calX\to\R$ be that arbitrary fixed predictor and
let $E=Y-M(X)$ be its signed error. Then
\begin{equation}\label{eq:shift-identity-intro}
F_{Y\mid X=x}(y)=F_{E\mid X=x}\bigl(y-M(x)\bigr).
\end{equation}
We call a weighted local empirical distribution of these errors a
Non-parametric Local Error Distribution (NLED). NLED estimates the signed-error
law around a query in a representation constructed from $X$ and the fixed
prediction $M(X)$, then shifts it by $M(x)$. It preserves skewness and
multimodality, supports arbitrary quantiles and downstream losses from one fit,
and requires no retraining of $M$. The deployed instantiation uses
nearest-neighbor matching, but the construction also covers kernel, forest, and
domain-specific weights.

By replacing a disjoint, predeclared taxonomy with overlapping, query-centered
neighborhoods, NLED trades an exact category-level guarantee for finer local
resolution. For example, a nominal 90\% Mondrian category can contain equal-mass
regions with 80\% and 100\% coverage: it is exactly valid as a category while
miscalibrated in both regions \citep{Bostrom2021}. A local residual distribution
can resolve such variation, but its accuracy then depends on the representation,
neighborhood, and available residual sample.

This construction draws on classical conditional CDF estimation, Cal-PIT's
local P--P maps \citep{Dey2025}, signed-error Mondrian CPDs
\citep{Bostrom2021}, and recent conformal methods that learn local residual
cutoffs using trees, metric neighborhoods, kernels, or asymmetric bands
\citep{Cabezas2025,LugosiMatabuena2026,Liu2026,Allain2026}. Against this
background, our contribution is a deployment-aware residual-distribution
formulation developed as a general, localizer-agnostic framework rather than a
single estimator: a weighted local empirical CDF of signed errors that
instantiates nearest-neighbor, kernel, forest, and matching localizers within one
construction, and recovers the underlying empirical residual law of
fixed-taxonomy calibration as its coarse-localizer special case. Within this
framework, representation, locality, and sampling errors separate and shrink
under stated assumptions.

Our contributions are:
\begin{itemize}
\item \textbf{A localizer-agnostic fixed-model residual-distribution layer.} We
formulate NLED as a weighted local empirical CDF of signed errors around a frozen
predictor, encompassing fixed-bin, nearest-neighbor, kernel, forest, and matching
localizers. One fit returns an all-level predictive distribution without
replacing $M$.

\item \textbf{Representation-aware local approximation.} The target is explicit:
NLED estimates the best representation-measurable residual law, and the
information lost through $\phi$ is separated from local estimation. We bound
complete-CDF error at each query by representation loss, Lipschitz locality bias,
and effective-sample error (\cref{thm:query-error}), controlling all interior
quantiles from one law.

\item \textbf{Proper-score accounting.} Specializing standard CRPS theory to a
fixed $M$ and representation $\phi$ separates excess risk exactly into
representation and local-estimation terms (\cref{eq:crps-decomposition}). The
latter depends on effective sample size and neighborhood radius
(\cref{eq:weighted-risk}). For $d_\calZ\ge2$, the resulting $k$-NN rate recovers
the known minimax distributional-regression rate of \citet{Pic2023} within the
fixed-model residual formulation.

\item \textbf{Conformal predictive distribution.} NLED-CPS rank-calibrates the
complete NLED CDF on an independent split. Standard CPS theory supplies exact
finite-sample marginal probabilistic validity, while DKW adds only a parametric
calibration term to a uniformly consistent input CDF
(\cref{eq:cps-efficiency}); this validity remains marginal rather than pointwise
conditional.

\item \textbf{Evaluation.} Across 26 tabular datasets and five full-data outer
folds, raw NLED reaches statistical parity in CRPS with per-fold-tuned
MondrianCPD (Holm-adjusted $p=0.80$) while remaining finite at every reported
level, where the tuned taxonomy yields infinite 99\% summaries on 20/26
datasets. At matched coverage, NLED-CPS is slightly narrower than the
taxonomy-based comparator. Retrained QRF ties NLED's all-method rank, wins more
datasets in their paired comparison without
reaching conventional significance after correction, and remains preferable
when the point model may be replaced. We report fold and dataset uncertainty, paired
tests, multi-level coverage, runtime, and all timeouts. We add NLED-CPS to
measure the accompanying coverage--sharpness cost of finite-sample calibration.
\end{itemize}
\section{Related Work}
\label{sec:related}

\paragraph{Conditional distributions and post-hoc recalibration.}
Local empirical conditional CDFs are classical, through kernels, nearest
neighbors, and forests \citep{Nadaraya1964,stone77,Hall1999,Akritas2001,
ElieDitCosaque2022}. Universal Wasserstein consistency for weighted empirical
conditional distributions is established by \citet{DombryModestePic2024}.
Quantile regression forests (QRF) likewise form weighted
empirical response distributions \citep{Meinshausen2006}. QRF is a strong supervised distributional learner but retrains a forest and
replaces the deployed point prediction; we include it as an unconstrained
reference rather than a feasible fixed-model wrapper. Most directly,
\citet{Dey2025} introduce Cal-PIT, which learns a feature-conditional P--P map to
diagnose and reshape an initial conditional density. If its initial CDF is a
fixed reference distribution shifted by $M(x)$ and its P--P map is estimated by
local empirical ranks, Cal-PIT algebraically recovers NLED. We therefore do not
claim a more general estimator than Cal-PIT: NLED is its transparent fixed-model
specialization, and our contribution is the point-model instantiation of this
family under the constraint that $M$ is fixed -- a generic weighted empirical
error distribution, analyzed as a representation-loss specialization of
standard CRPS approximation/estimation theory \citep{DombryZaoui2024}, with an
optional conformal predictive-system layer added on top. The $k$-NN CRPS minimax rate
itself is known from distributional regression \citep{Pic2023}; we show how
NLED inherits it in representation space.

\paragraph{Conformal predictive distributions.}
Conformal prediction gives finite-sample marginal coverage under exchangeability
\citep{Vovk2005,Papadopoulos2002,Angelopoulos2022,Fontana2022}; CQR and
distributional conformal prediction adapt intervals using learned quantiles or
CDFs \citep{Romano2019,Chernozhukov2021}. Conformal predictive systems instead
output randomized predictive CDFs \citep{Vovk2019}. Closest to NLED,
Mondrian conformal predictive distributions (CPDs) fit one signed-error
predictive CDF per taxonomy category fixed before residual calibration, commonly
bins of $M(x)$, and improve CRPS over a global CPD \citep{Bostrom2021}. \citet{Sesia2021} learn conditional
histograms to adapt interval shape to local skewness, occupying a middle point
between fixed prediction bins and fully continuous neighborhoods. Their exact
guarantee is conditional on the chosen category and does not control
heterogeneity inside it: subgroup under- and
over-coverage may cancel at category level. NLED replaces a fixed taxonomy by
overlapping, query-centered representation neighborhoods. This can reduce population
approximation error when residual laws vary within prediction bins, but loses
the exact within-category rank argument and increases finite-sample variance.
In our terms, uniform weighting within a fixed category recovers its empirical
residual law; MondrianCPD adds randomized ranks and endpoint conventions to
obtain category-conditional validity. Our NLED-CPS layer restores finite-sample
\emph{marginal} probabilistic validity,
while the within-neighborhood interpretation remains an approximation rather
than a pointwise conditional guarantee.

\paragraph{Local and representation-conditional conformal inference.}
Locart learns feature partitions from absolute residuals and calibrates one
symmetric interval per tree leaf; Loforest averages leaf cutoffs
\citep{Cabezas2025}. \citet{LugosiMatabuena2026} estimate a local $k$-NN
residual-distance quantile for metric-space prediction balls and prove
consistency, while \citet{Allain2026} learn asymmetric lower/upper conformal
bands with penalized kernel sum-of-squares. These methods estimate one set at a
chosen level rather than a signed full distribution. SpeedCP conditions
RKHS-based conformal cutoffs on learned low-rank embeddings and gives an
estimable kernel-local coverage gap with a fast solution-path algorithm
\citep{Liu2026}. NLED occupies a complementary point: simple empirical
full-distribution estimation, one fit for all levels, and CRPS as its native
risk. As with other local conformal approaches, exact distribution-free
conditional validity would require additional structure.

\paragraph{Local calibration and distributional regression.}
Multicalibration and kernel-local calibration require calibration over rich
subgroup or neighborhood classes \citep{HebertJohnson2018,Luo2022,Vashistha2025}.
NLED estimates a response distribution rather than only testing a scalar
calibration condition. Parametric and distributional methods -- including deep
ensembles, MC dropout, NGBoost, and distributional forests -- learn predictive
families directly \citep{Lakshminarayanan2017,Gal2016,Duan2019,Schlosser2019}.
When correctly specified, these methods may be more efficient, but they require
retraining. NLED instead retains an arbitrary deployed point model and targets
aleatoric variation around its predictions, leaving epistemic uncertainty in
$M$ outside its scope.

\paragraph{Proper scoring.}
CRPS is strictly proper and measures integrated squared CDF error
\citep{Gneiting2007,Pic2023}. Generic model-fitting and selection bounds under
CRPS are developed by \citet{DombryZaoui2024}. These identities drive our
representation specialization and separate NLED from
interval-only methods: coverage of one set does not determine the quality of an
entire predictive law. We report CRPS only as native for distribution-valued
methods; interval score, coverage, and width provide the fair comparison to
interval-only baselines.
\section{Method}
\label{sec:method}

\subsection{Post-hoc predictive distributions}
We observe an independent calibration sample
$\calD_n=\{(X_i,Y_i)\}_{i=1}^n$, with $X_i\in\calX$ and $Y_i\in\R$.
Throughout, $M:\calX\to\R$ is an arbitrary fixed predictor trained on separate
data; all statements are conditional on $M$. Define the signed error
$E=Y-M(X)$ and $E_i=Y_i-M(X_i)$. Then
\begin{equation}\label{eq:shift}
F_{Y\mid X=x}(y)=F_{E\mid X=x}\bigl(y-M(x)\bigr).
\end{equation}
Thus a full predictive distribution can be added without retraining $M$ by
estimating its conditional error law. We call the weighted local empirical
residual-distribution construction below an NLED, a localizer-agnostic post-hoc
framework for fixed-model predictive distributions.

Let $\phi:\calX\to\calZ$ be a fixed model-derived representation and
$Z=\phi(X)$. For a query $z$, let nonnegative weights $w_{n,i}(z)$ be measurable
with respect to $Z_1,\ldots,Z_n$ and satisfy $\sum_iw_{n,i}(z)=1$. The weighted
NLED error CDF and induced predictive CDF are
\begin{align}
\widehat H_z(e)&=\sum_{i=1}^n w_{n,i}(z)\1\{E_i\le e\},
\label{eq:nled-weighted}\\
\widehat G_x(y)&=\widehat H_{\phi(x)}\bigl(y-M(x)\bigr).
\label{eq:nled-predictive}
\end{align}
This framework includes our default uniform $k$-nearest-neighbor weights as well
as kernels, forest weights, and domain-specific matching rules. Uniform weights
within a fixed category recover its empirical residual law; continuous
localizers instead form overlapping, query-dependent neighborhoods. Signed-error
quantiles give potentially asymmetric intervals
$[M(x)+\widehat q_{\alpha/2}(x),M(x)+\widehat q_{1-\alpha/2}(x)]$ and one fit
provides every level $\alpha$. \Cref{alg:nled} summarizes the distribution-fit
construction and the optional independent CPS calibration applied only after
that predictive CDF is fixed.

\begin{algorithm}[t]
\caption{Weighted NLED with optional CPS calibration}
\label{alg:nled}
\begin{algorithmic}[1]
\REQUIRE fixed predictor $M$; distribution-fit sample $\calD_n$; model-derived
representation $\phi$; localizer $w$; optional independent CPS sample $\calD_m^c$
\STATE Compute $E_i\leftarrow Y_i-M(X_i)$ and $Z_i\leftarrow\phi(X_i)$
\STATE Build the localizer over $\{(Z_i,E_i)\}_{i=1}^n$
\FOR{query $x$}
\STATE $z\leftarrow\phi(x)$; obtain weights $w_i(z)$
\STATE $\widehat H_z(e)\leftarrow\sum_iw_i(z)\1\{E_i\le e\}$
\STATE $\widehat G_x(y)\leftarrow\widehat H_z(y-M(x))$
\ENDFOR
\IF{$\calD_m^c$ is supplied}
\STATE Compute fixed PIT scores $V_j\leftarrow\widehat G_{X_j^c}(Y_j^c)$
\STATE Return randomized rank CDF $Q$ from \eqref{eq:nled-cps}
\ELSE
\STATE Return raw predictive CDF $\widehat G$
\ENDIF
\end{algorithmic}
\end{algorithm}

The representation changes the estimand from $F_{E\mid X=x}$ to
$H_z:=F_{E\mid Z=z}$, and the two coincide only when $E\perp X\mid Z$. Our
theory separates the resulting representation cost from finite-sample local
estimation.

Applying the distributional Stone theorem of \citet{DombryModestePic2024} to
$(Z,E)$ shows that $\widehat H_Z$ is universally consistent in Wasserstein
distance whenever the weights satisfy Stone's conditions and $E$ has the
required finite moment, covering standard $k$-NN, kernel, and forest weights. Since
the limit is $F_{E\mid Z}$ rather than $F_{E\mid X}$, the next results quantify
the approximation introduced by the representation.

Define the representation gap at a query by
\[
\Delta_\phi(x)=\sup_e|F_{E\mid X=x}(e)-H_{\phi(x)}(e)|,
\]
which vanishes when $\phi$ retains all information relevant to the residual law.

\subsection{Representation and estimation error under CRPS}
To identify what a local residual law can and cannot recover, let
$\operatorname{CRPS}(G,y)=\int_\R(G(t)-\1\{y\le t\})^2dt$ and
$\mathcal R(G)=\E[\operatorname{CRPS}(G_X,Y)]$. Assume the conditional laws have
finite first moments. Consider the post-hoc wrapper class
\[
\mathcal G_{M,\phi}=\{G^J_x(y)=J_{\phi(x)}(y-M(x)):J_z\text{ is a CDF}\}.
\]

The standard CRPS regret identity expresses excess risk as integrated squared
CDF error \citep{Pic2023,DombryZaoui2024}. Here
$H_Z(e)=\E[F_{E\mid X}(e)\mid Z]$ is the conditional $L^2$ projection onto
$\sigma(Z)$. Consequently the optimal member of $\mathcal G_{M,\phi}$ is
$G^*_{M,\phi,x}(y)=H_{\phi(x)}(y-M(x))$, and orthogonality gives
\begin{align}
\mathcal R(\widehat G)-\mathcal R(F_{Y\mid X})
={}&\underbrace{\E\!\int_\R
 (\widehat H_Z(e)-H_Z(e))^2de}_{\mathcal E_n:\ \text{estimation error}}
\nonumber\\[-1mm]
&+\underbrace{\E\!\int_\R
 (H_Z(e)-F_{E\mid X}(e))^2de}_{\mathcal A(M,\phi):\ \text{representation loss}}.
\label{eq:crps-decomposition}
\end{align}
Specializing the usual approximation/estimation decomposition to the
information retained by $\phi$ makes the two sources of error explicit: more
calibration data can reduce $\mathcal E_n$ but not $\mathcal A(M,\phi)$.
If $E\perp X\mid Z$ (residual sufficiency), then $\mathcal A(M,\phi)=0$: the
complex location $M(X)$ may depend on all of $X$, while NLED only estimates a
lower-dimensional error law. Residualization can therefore remove location
variation before estimating that law. The decomposition also clarifies the
relation to Mondrian predictive systems: a fixed taxonomy $C=\kappa(X)$ incurs
$\mathcal A(M,C)$; if $C$ is a coarsening of $Z$, conditional-projection
monotonicity gives $\mathcal A(M,Z)\le\mathcal A(M,C)$, although the coarser
estimator can have lower finite-sample variance.

\subsection{Lipschitz risk and a minimax specialization}
\label{sec:theory}
Assume that the representation-conditional CDF is uniformly Lipschitz:
\begin{equation}\label{eq:lipschitz}
\sup_e|H_z(e)-H_{z'}(e)|\le L\rho(z,z').
\end{equation}
Define the effective sample size and weighted radius as
\begin{align*}
n_{\rm eff}(z)&=\Big(\sum_iw_{n,i}(z)^2\Big)^{-1},\\
b_n(z)&=\sum_iw_{n,i}(z)\rho(Z_i,z).
\end{align*}
The bound below separates information lost through $\phi$, discrepancy between
the query and its weighted neighbors, and sampling variation from the effective
number of neighbors.

\begin{theorem}[Query-specific full-CDF error]\label{thm:query-error}
Fix a query $x$ for which the conditional CDFs are defined. For a universal
constant $C$ and any $\delta\in(0,1)$, conditional on $Z_{1:n}$, with probability
at least $1-\delta$,
\begin{align}\label{eq:query-error}
&\sup_y|\widehat G_x(y)-F_{Y\mid X=x}(y)|\nonumber\\
&\quad\le \Delta_\phi(x)+L b_n(\phi(x))
+C\sqrt{\log(2/\delta)/n_{\rm eff}(\phi(x))}.
\end{align}
For uniform $k$-NN weights, $n_{\rm eff}=k$ and $b_n(z)\le r_k(z)$, where
$r_k(z)$ is the distance to the $k$th nearest calibration representation. Thus
the bound becomes
$\Delta_\phi(x)+Lr_k(\phi(x))+C\sqrt{\log(2/\delta)/k}$.
\end{theorem}
\begin{proof}
Write $z=\phi(x)$, $w_i=w_{n,i}(z)$, and
$\bar H_z(e)=\sum_iw_iH_{Z_i}(e)$. For every $e$,
\begin{align*}
\widehat H_z(e)-F_{E\mid X=x}(e)
={}&\{\widehat H_z(e)-\bar H_z(e)\}\\
&+\{\bar H_z(e)-H_z(e)\}\\
&+\{H_z(e)-F_{E\mid X=x}(e)\}.
\end{align*}
The last term is bounded uniformly by $\Delta_\phi(x)$, and
\eqref{eq:lipschitz} gives
$\|\bar H_z-H_z\|_\infty\le
\sum_iw_iL\rho(Z_i,z)=Lb_n(z)$.

It remains to control
$S=\sup_e|\sum_iw_i\{\1(E_i\le e)-H_{Z_i}(e)\}|$. Conditional on $Z_{1:n}$,
the residuals are independent and each summand is centered. Conditional
symmetrization with independent Rademacher signs $\epsilon_i$ gives
\begin{equation*}
\E[S\mid Z_{1:n}]
\le2\E\!\left[\sup_e\left|\sum_iw_i\epsilon_i\1(E_i\le e)\right|
\middle|Z_{1:n}\right].
\end{equation*}
For fixed residuals, order the indices by $E_i$. As $e$ varies, a threshold adds
indices in that order, so the supremum is bounded by the largest absolute partial
sum. Doob's $L^2$ maximal inequality therefore bounds the inner Rademacher
expectation by $2(\sum_iw_i^2)^{1/2}$, and hence
$\E[S\mid Z_{1:n}]\le4(\sum_iw_i^2)^{1/2}$. Replacing $E_i$ can change $S$ by at
most $w_i$. McDiarmid's inequality then implies, with conditional probability at
least $1-\delta$,
\begin{align*}
S&\le4\Big(\sum_iw_i^2\Big)^{1/2}
 +\sqrt{\frac{\log(1/\delta)}{2}\sum_iw_i^2}\\
&\le6\sqrt{\log(2/\delta)\sum_iw_i^2}.
\end{align*}
These standard symmetrization and bounded-difference steps are given, for
example, by \citet[Ch.~13]{BoucheronLugosiMassart2013}. Combining the three
terms and using the shift identity proves the first claim with $C=6$. Uniform
$k$-NN weights have $\sum_iw_i^2=1/k$, and their weighted radius is at most
$r_k(z)$, proving the specialization.
\end{proof}
For the identity representation, $\Delta_\phi(x)=0$; if $k$ grows while
$r_k(x)$ vanishes, the $k$-NN bound converges to zero. Unlike validity for one
fixed category, the bound targets each query and the complete CDF; under standard
quantile regularity it controls all interior quantiles simultaneously.

For the integrated risk statements below, additionally assume that $E$ lies in
an interval of length $B<\infty$. The same conditional variance--bias calculation
used in weighted distributional regression \citep{DombryModestePic2024,Pic2023}
gives
\begin{equation}\label{eq:weighted-risk}
\E\!\left[\int(\widehat H_z-H_z)^2de\mid Z_{1:n}\right]
\le \frac{B}{4n_{\rm eff}(z)}+BL^2b_n(z)^2.
\end{equation}
For uniform $k$-NN weights and a regular $d_\calZ$-dimensional design, standard
nearest-neighbor radius bounds \citep{BiauDevroye2015} give
\begin{equation}\label{eq:knn-crps-rate}
\mathcal E_n\le C\{k^{-1}+(k/n)^{2/d_\calZ}\},
\end{equation}
so $k\asymp n^{2/(2+d_\calZ)}$ gives
$\mathcal E_n=O(n^{-2/(2+d_\calZ)})$ for the full-CDF CRPS risk. Under the
bounded Lipschitz class and residual sufficiency, this matches the minimax
distributional-regression rate proved by \citet{Pic2023} for $d_\calZ\ge2$ (the
case $d_\calZ=1$ falls outside their stated regime). Thus the fixed-$M$ residual
wrapper attains the known rate in representation space, with its remaining cost
captured by the representation loss in \eqref{eq:crps-decomposition}. For
unbounded errors, the same analysis requires appropriate tail moments or a
weighted version of CRPS.

\begin{remark}[Uniform CDF and quantile rates]\label{rem:rates}
A companion uniform-CDF bound is
$\sup_e|\widehat H_z(e)-H_z(e)|=O_\Prob(k^{-1/2}+r_k(z))$; at the
balanced $k$, this is $O_\Prob(n^{-1/(2+d_\calZ)})$.
Under residual sufficiency and positive density at the target quantiles, it yields
simultaneous consistency of all interior quantiles and intervals. Reducing
$d_\calZ$ improves the estimation exponent only while the representation loss and
smoothness constants remain controlled, so this local result depends on the
stated assumptions rather than a distribution-free conformal argument.
\end{remark}

\subsection{NLED as a conformal predictive system}
\label{sec:cps}
We add an optional calibration layer without reducing NLED to one scalar interval.
Fit $\widehat G$ on an independent distribution-fit split. On a fresh CPS
calibration split $\{(X_j^c,Y_j^c)\}_{j=1}^m$, form the isotonic conformity scores
$V_j=\widehat G_{X_j^c}(Y_j^c)$. For a candidate $(x,y)$ set
$V(x,y)=\widehat G_x(y)$, and let $N_<(x,y)$ and $N_=(x,y)$ count calibration
scores strictly below and equal to $V(x,y)$. The randomized split conformal
predictive system, for $\tau\sim U(0,1)$, is
\begin{equation}\label{eq:nled-cps}
Q_x(y;\tau)=
\begin{cases}
0, & y=-\infty,\\
\dfrac{N_<+\tau(N_=+1)}{m+1}, & y\in\R,\\
1, & y=+\infty.
\end{cases}
\end{equation}
This is NLED-CPS. The endpoint convention is that of a randomized predictive
system; randomization handles atoms of the empirical rank law.

By the standard randomized-rank argument for conformal predictive systems
\citep{Vovk2019,Bostrom2021}, exchangeability of the CPS split and test point
implies $Q_X(Y;\tau)\sim\operatorname{Unif}(0,1)$ conditional on the data used
to fit $M$, $\phi$, and $\widehat G$. Thus $Q$ yields finite-sample marginal
validity at every level; within a fixed model-derived Mondrian taxonomy, the same
argument applies category-wise.

Conformalization preserves this rate only under a separate uniform input-CDF
assumption, which is stronger than the query-specific bound above. If the true
CDF and fitted PIT-score distribution are continuous and
$\sup_{x,y}|\widehat G_x(y)-F_{Y\mid X=x}(y)|=O_\Prob(a_n)$, the DKW inequality
\citep{Massart1990} for a CPS split of size $m$ gives
\begin{equation}\label{eq:cps-efficiency}
\sup_{x,y}|Q_x(y)-F_{Y\mid X=x}(y)|
=O_\Prob(a_n+m^{-1/2}).
\end{equation}
On bounded support the corresponding excess CRPS is
$O_\Prob(a_n^2+m^{-1})$. With $m\asymp n$, the additional conformal term
$m^{-1}$ is lower order than the $k$-NN rate above.

Thus NLED and CPS address complementary goals: the former estimates a local law
efficiently under smoothness assumptions, while the latter supplies finite-sample
marginal probabilistic validity; exact pointwise conditional coverage would
still require additional structure.

\subsection{Instantiation}
Our experiments fit $M$ as a LightGBM regressor, standardize $M(X)$ on the
calibration split, concatenate it with standardized $X$, and apply one
unwhitened PCA. For fixed $M$ this remains a model-derived feature
representation and gives the prediction coordinate no separately tuned weight.
Retained variance and $k$ are selected per outer fold from a small candidate
grid by inner-fold CRPS (\cref{sec:method-scoring}), using only that fold's own
calibration data. NLED-CPS splits calibration data between local-CDF
fitting and CPS rank calibration, selects its representation the same way on
the fitting split, and applies Gaussian-kernel smoothing to the local empirical
CDF to obtain a continuous full-support conformity score. Its reported
intervals use the finite-sample adjusted conformal quantile of the two-sided
PIT score; raw NLED remains the unsmoothed empirical distribution.
\section{Experiments}
\label{sec:experiments}
\begin{table*}[t]
\centering
\caption{Fixed-model results over 26 datasets and five outer folds
(mean\,$\pm$\,dataset SD; scores and widths normalized by test-fold target SD).
Ranks use five complete methods. $^\dagger$SpeedCP values are conditional on
completion, so Finite@99 is 11/11; other denominators are 26. NLED versus tuned
MondrianCPD: Holm-adjusted paired-CRPS $p=0.80$. Complete counts primary 95\% runs; wall time is the median of
per-dataset method-fold medians.}
\label{tab:kfold-summary}
\small
\setlength{\tabcolsep}{2pt}
\begin{tabular}{lcccccccc}
\toprule
Method & CRPS rank & Norm. CRPS & Int.@95 & Width@95 &
Cov.@95 (\%) & Finite@99 & Complete & Wall s \\
\midrule
NLED & 1.42 & 0.196\,$\pm$\,0.119 & 2.071\,$\pm$\,1.121 & 1.307\,$\pm$\,0.813 & 92.7\,$\pm$\,0.9 & 26/26 & 130/130 & 15.6 \\
NLED-CPS & 2.81 & 0.199\,$\pm$\,0.120 & 2.115\,$\pm$\,1.145 & 1.547\,$\pm$\,0.901 & 95.5\,$\pm$\,0.7 & 26/26 & 130/130 & 17.0 \\
Cal-PIT & 4.08 & 0.229\,$\pm$\,0.135 & 2.945\,$\pm$\,1.850 & 1.553\,$\pm$\,1.280 & 90.8\,$\pm$\,3.3 & 26/26 & 130/130 & 24.3 \\
SpeedCP$^\dagger$ & -- & 0.254\,$\pm$\,0.142 & 2.970\,$\pm$\,1.634 & 1.634\,$\pm$\,1.044 & 92.6\,$\pm$\,2.5 & 11/11 & 42/130 & 635.4 \\
MondrianCPD & 1.88 & 0.195\,$\pm$\,0.117 & 2.055\,$\pm$\,1.079 & 1.596\,$\pm$\,0.902 & 95.6\,$\pm$\,0.6 & 6/26 & 130/130 & 15.8 \\
SplitConf & 4.81 & 0.229\,$\pm$\,0.132 & 2.457\,$\pm$\,1.321 & 1.605\,$\pm$\,0.961 & 95.0\,$\pm$\,0.3 & 25/26 & 130/130 & 14.4 \\
\bottomrule
\end{tabular}
\end{table*}
 
\subsection{Evaluation design}
We evaluate 11 methods on 26 public tabular regression datasets from UCI, OpenML,
and scikit-learn \citep{uci,openml,Pedregosa2011}, spanning approximately
$1$k--$54$k observations and 4--81 features. We use five deterministic outer
folds: every fold partitions the data 60/20/20 into proper training,
calibration, and untouched test observations, and every observation appears in
exactly one outer test fold. Features use proper-training standardization,
targets remain in natural units, and calibration and test partitions are
uncapped. The code artifact contains the exact loaders and deterministic split
logic.

Every method--dataset--fold run receives an 8-CPU, 32-GiB worker and a 20-minute
wall-clock budget. Timeouts remain missing outcomes with elapsed time recorded;
all other runs receive the full data. We aggregate completed outer folds per dataset
and report uncertainty across datasets and folds. Paired Wilcoxon tests compare
NLED with each other method; Holm adjusts the ten roster-defined primary
normalized-CRPS contrasts with \{NLED-CPS, Cal-PIT, SpeedCP, MondrianCPD,
SplitConf, QRF, NGBoost, BayesR, MCDrop, CQR\} \citep{Demsar2006}.

\subsection{Methods and scoring}
Our primary constraint is that $M$ is already deployed and may not be retrained or
replaced. The post-hoc panel is raw NLED, NLED-CPS, Cal-PIT \citep{Dey2025},
SpeedCP \citep{Liu2026}, MondrianCPD \citep{Bostrom2021}, and Split Conformal
\citep{Papadopoulos2002}, all wrapped around the same LightGBM $M$ \citep{Ke2017}.
QRF \citep{Meinshausen2006}, NGBoost \citep{Duan2019}, Bayesian ridge
\citep{Pedregosa2011}, MC dropout \citep{Gal2016}, and CQR \citep{Romano2019}
retrain a predictive model, so they serve as references rather than feasible
alternatives under the fixed-$M$ constraint.

\label{sec:method-scoring}
NLED's representation family is joint unwhitened PCA of standardized $[X,M(X)]$
(\cref{sec:representation-design}); within it, $k$ and retained variance are
selected per outer fold from an inner four-fold split of that fold's own
calibration data (candidates $k\in\{50,100,200\}$, retention
$\in\{0.50,0.80,0.90\}$), scored by mean inner-fold CRPS with no cross-dataset
information. NLED-CPS runs the same selection on its distribution-fit
calibration split, inheriting NLED's choice for that fold. MondrianCPD's bin
count is selected with the same per-fold rigor, from candidates
$\{3,5,8,10,15\}$ by inner four-fold CRPS, but scored using only
$X_{\rm train}$ rather than calibration data: its finite-sample
category-conditional validity requires the taxonomy to be independent of the
calibration residuals used for rank calibration, so the selection never
touches them. MondrianCPD also uses no global fallback. The separately uploaded
Supplementary Document records the remaining hyperparameters and endpoint
conventions.

CRPS is the primary distributional score; we also report interval score,
coverage, width, and fit-plus-predict runtime \citep{Gneiting2007}. NLED,
NLED-CPS, Cal-PIT, QRF, NGBoost, Bayesian ridge, and MC dropout output sampleable
distributions. MondrianCPD is a randomized rank predictive system; its finite
empirical representative supplies sample CRPS. SpeedCP, Split Conformal, and CQR
are interval-only, so their marked CRPS values use the same
uniform-inside-interval proxy. We interpret those methods primarily through
interval score and coverage rather than treating the proxy as a native
distributional score.

\subsection{Full-data outer-fold comparison}
\Cref{tab:kfold-summary} reports the primary fixed-model scores, interval
quality, coverage, finite-interval reliability, completion, and wall-time
trade-offs. Among the five complete fixed-model wrappers, NLED and tuned
MondrianCPD are statistically indistinguishable in normalized CRPS (NLED wins
16 versus 10 datasets; Holm-adjusted Wilcoxon $p=0.80$). MondrianCPD has
nominally lower mean CRPS and interval score and higher 95\% coverage. Raw NLED
is narrower (1.307 versus 1.596) but under-covers (92.7\% versus 95.6\%), so this
is not dominance. At matched coverage, NLED-CPS has width 1.547 at 95.5\%
versus MondrianCPD's 1.596 at 95.6\%. The qualitative difference is
extreme-level availability: NLED is finite on 26/26 datasets versus 6/26
(\cref{tab:kfold-summary}). Retrained QRF ties NLED's
all-method rank (2.31) and wins more datasets in their paired comparison (19
versus 7; raw $p=0.027$, Holm-adjusted $p=0.054$). NLED's empirical distinction
is therefore a well-defined all-level law around a fixed $M$ at parity CRPS, not
aggregate CRPS dominance; retraining remains preferable when the point model may
be replaced. The Supplementary Document
also reports complete per-dataset CRPS results for both the post-hoc panel and
retrained references.

\begin{table}[t]
\centering
\caption{Coverage (\%; mean\,$\pm$\,dataset SD). $^\dagger$SpeedCP uses 42/130
completed runs. NLED-CPS has marginal validity, MondrianCPD category-conditional
validity, and raw NLED only asymptotic consistency.}
\label{tab:kfold-coverage}
\small
\setlength{\tabcolsep}{1pt}
\begin{tabular}{lcccc}
\toprule
Method & 80\% & 90\% & 95\% & 99\% \\
\midrule
NLED & 77.4\,$\pm$\,1.7 & 87.6\,$\pm$\,1.1 & 92.7\,$\pm$\,0.9 & 96.8\,$\pm$\,0.9 \\
NLED-CPS & 80.5\,$\pm$\,1.6 & 90.6\,$\pm$\,1.5 & 95.5\,$\pm$\,0.7 & 99.0\,$\pm$\,0.6 \\
Cal-PIT & 77.4\,$\pm$\,6.5 & 85.7\,$\pm$\,4.3 & 90.8\,$\pm$\,3.3 & 95.0\,$\pm$\,2.7 \\
SpeedCP$^\dagger$ & 78.3\,$\pm$\,2.7 & 87.6\,$\pm$\,2.6 & 92.6\,$\pm$\,2.5 & 96.2\,$\pm$\,2.4 \\
MondrianCPD & 80.6\,$\pm$\,0.7 & 90.6\,$\pm$\,0.6 & 95.6\,$\pm$\,0.6 & 99.7\,$\pm$\,0.3 \\
SplitConf & 79.9\,$\pm$\,0.6 & 89.9\,$\pm$\,0.5 & 95.0\,$\pm$\,0.3 & 99.1\,$\pm$\,0.2 \\
\bottomrule
\end{tabular}
\end{table}
 
\Cref{tab:kfold-coverage} shows calibration at all requested nominal levels.
Raw NLED is sharp but under-covers (92.7\% at nominal 95\%), whereas NLED-CPS
reaches 95.5\% and MondrianCPD 95.6\%. At nominal 80/90/95/99\%, NLED-CPS is
80.5/90.6/95.5/99.0 and MondrianCPD is 80.6/90.6/95.6/99.7. MondrianCPD uses
extended-real endpoints in 76.9\% of its 99\% dataset summaries (Finite@99,
\cref{tab:kfold-summary}), so its 99\%
mean width and interval score are infinite by construction. Complete counts
primary 95\% runs: SplitConf is 130/130 there but 25/26 at Finite@99 because
its 84-point moneyball calibration split cannot support a 99\% finite-sample
cutoff. SpeedCP completes only 42 of 130 full-data method-folds within 20
minutes, so \cref{tab:kfold-summary} reports its scores on completed runs but
omits it from the ranks. The separately uploaded Supplementary Code and Data
Package contains the exact scripts and configurations needed to regenerate the
multi-level scores and runtime diagnostics.

\begin{figure}[t]
\centering
\includegraphics[width=0.47\textwidth]{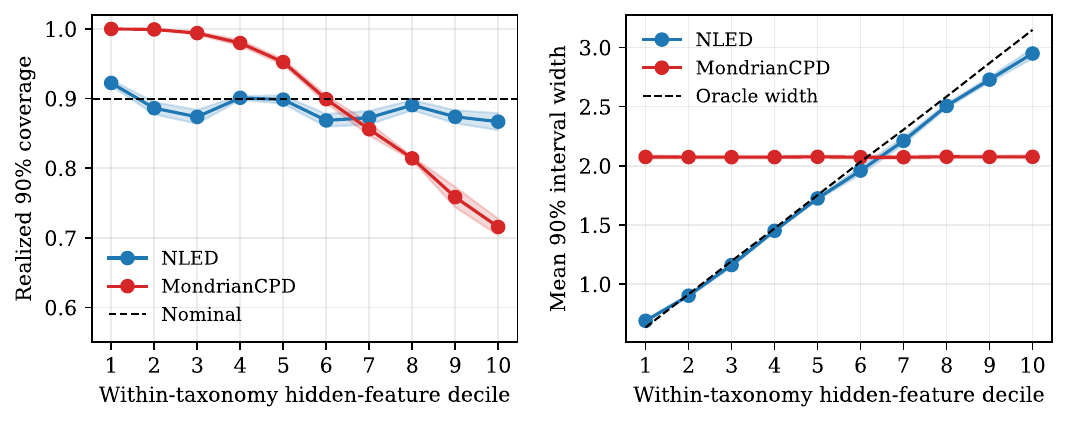}
\caption{Controlled heteroscedasticity with fixed $M(U,V)=U$: mean\,$\pm$\,SE
across five repetitions by within-category $V$ decile. MondrianCPD keeps one
category-wide width as oracle width grows; NLED adapts locally.}
\label{fig:locality-mechanism}
\end{figure}

The benchmark aggregates many sources of variation, so we isolate the locality
mechanism in a construction where a prediction taxonomy is deliberately
uninformative about residual scale. We draw $U,V\stackrel{\rm iid}{\sim}
\mathrm{Unif}(-1,1)$, fix the immutable oracle predictor $M(U,V)=U$, and set
$Y=U+\sigma(V)\epsilon$, where $\epsilon\sim\mathcal N(0,1)$ and
$\sigma(v)=0.15+0.85(v+1)/2$. Five training-fixed Mondrian categories are formed
from $M=U$ and therefore conceal $V$, although $V$ determines the noise level.
Across five independent 60/20/20 repetitions, \cref{fig:locality-mechanism}
shows the resulting contrast by within-category $V$ decile: MondrianCPD retains
roughly constant width (about 2.07) while coverage falls from 100.0\% to 71.6\%;
NLED's local width rises from 0.69 to 2.95 with the oracle scale and its coverage
is more stable (92.2\% to 86.7\%). This controlled contrast demonstrates the
adaptation mechanism behind NLED, while leaving coverage guarantees to the
separate conformal layer.

\subsection{Representation and neighborhood design}
\label{sec:representation-design}
Development-time comparisons on ten datasets informed the representation before
the outer-fold evaluation; those ten datasets are part of the 26 evaluated, so
the representation family -- though not the per-fold $k$ and retention -- was
chosen with prior exposure to a subset of the benchmark. Model-aware PCA
concatenates standardized $X$ and fixed $M(X)$ before projection, assigning no
separately tuned post-projection
weight. At 90\% retention it beats pure PCA on 9/10 development datasets (paired
Wilcoxon $p=0.027$) and the UMAP baseline on 9/10 ($p=0.0059$), matching
independent evidence that supervised UMAP underperforms for regression response
information \citep{Zhang2026}. This
comparison fixed the representation family; the joint trajectories reported in
the Supplementary Document motivated the $k$ and retention candidates selected
per fold in \cref{sec:method-scoring}, showing little CRPS sensitivity to
80--99\% retention once $k\ge50$ and materially better coverage from $k=50$ to
$k=100$. NLED-CPS is preferable when finite-sample marginal validity
outweighs its width and calibration-data cost.

\section{Discussion}
\label{sec:discussion}

The practical choice depends on whether the deployed predictor can be replaced.
When retraining is possible, QRF learns response-aware forest neighborhoods and
achieves lower mean normalized CRPS in our outer-fold comparison
\citep{Meinshausen2006}. When $M$ must remain fixed, NLED leaves its point
predictions unchanged and estimates only the surrounding error law.

Once $M$ is fixed, accuracy depends on what the representation preserves and how
broadly residuals are pooled. Distributional Stone results give consistency of
the weighted empirical law under weak conditions \citep{DombryModestePic2024};
the CRPS rate in \cref{eq:knn-crps-rate} requires the stronger smoothness and
design assumptions studied by \citet{Pic2023}. CPS addresses calibration rather
than local estimation. Its independent rank split gives finite-sample marginal
validity \citep{Vovk2019}, with the efficiency cost in
\cref{eq:cps-efficiency}, but it does not imply pointwise conditional coverage
\citep{Barber2021}.

The pooling choice also explains the MondrianCPD result. A taxonomy frozen before
calibration has a finite-sample rank guarantee within each category, yet can hide
compensating under- and over-coverage inside that category \citep{Bostrom2021}.
Continuous neighborhoods can resolve this variation at the cost of a smaller
effective sample. \Cref{fig:locality-mechanism} isolates the first side of that
trade-off: when prediction categories conceal smoothly changing residual scale,
a category-wide interval cannot adapt its width. The second side appears on
real data. With the conventional five-bin taxonomy, MondrianCPD's exact
order-statistic endpoints are infinite at 99\% on 6/26 datasets (23.1\%). Both
configurations remain statistically indistinguishable from NLED
(Holm-adjusted $p=0.25$ fixed; $p=0.80$ tuned). Per-fold bin-count selection
(\cref{sec:method-scoring}) lowers mean CRPS but raises that count to 20/26
(76.9\%; \cref{tab:kfold-summary}), exposing a sharper trade-off between fit
and extreme-level availability. More generally, a complete CDF supports
arbitrary quantiles and application-specific losses without refitting, unlike
the interval-only proxy used for SpeedCP, Split Conformal, and CQR.

NLED stores $O(nd_\calZ)$ representation values and $n$ residuals; retrieval
costs $O(nd_\calZ)$ per query plus selected-residual processing.

The query theorem covers one fixed $x$, not a prediction stream. Both $M$ and
$\phi$ are fixed; PCA can discard residual-relevant directions or duplicate
$M(X)$. NLED models aleatoric, not epistemic, uncertainty. Unbounded outcomes
need tail moments or weighted scores; sparse neighborhoods, delayed labels, and
distribution shift require fallback or recalibration.
\section{Conclusion}
\label{sec:conclusion}

NLED turns frozen predictions into query-local distributions without retraining.
Its error decomposition recovers the known minimax $k$-NN CRPS rate; NLED-CPS
adds finite-sample marginal validity. NLED matches tuned MondrianCPD in CRPS
without a taxonomy and stays finite at every level.
 \FloatBarrier

\bibliography{references}

\end{document}